\documentclass[letterpaper,10pt,conference]{ieeeconf}
\IEEEoverridecommandlockouts
\usepackage{amsmath}
\usepackage{amssymb}
\usepackage{array}
\usepackage{algorithm}
\usepackage{algpseudocode}
\usepackage{booktabs}
\usepackage{cite}
\usepackage{multirow}
\usepackage{graphicx}
\usepackage{tikz}
\usepackage{xcolor}
\usepackage{url}
\usepackage{flushend}
\usetikzlibrary{arrows.meta,positioning,fit,decorations.pathreplacing}
\newcolumntype{L}[1]{>{\raggedright\arraybackslash}p{#1}}
\title{\LARGE \bf ResetGuard: Preparing Context Resets Ahead of Demand\\
in On-Device Streaming Vision--Language Navigation}
\author{Seungtae Hong$^{1,2}$, Seongjin Yun$^{1}$, and Jeong-Si Kim$^{1}$%
\thanks{This work has been submitted to the IEEE for possible publication. Copyright may be transferred without notice, after which this version may no longer be accessible.}%
\thanks{$^{1}$The authors are with the Electronics and Telecommunications Research Institute (ETRI), Daejeon 34129, Republic of Korea. \textit{(Corresponding author: Seungtae Hong, e-mail: sthong@etri.re.kr.)}}%
\thanks{$^{2}$Seungtae Hong is also with Artificial Intelligence, University of Science and Technology (UST), Daejeon 34113, Republic of Korea.}%
}

\begin{document}
\raggedbottom
\clubpenalty=10000
\widowpenalty=10000
\maketitle
\thispagestyle{empty}
\pagestyle{empty}

\begin{abstract}
A streaming vision--language navigation policy can meet its average decision budget yet stall whenever it reconstructs bounded context. ResetGuard's Exact lifecycle reuses visual features by observation identity without retraining. Its Early lifecycle prepares the deterministic reset prefix in isolated future key--value state. Preparation resumes between transformer blocks on the live worker, and only a complete plan matching the reset request activates. Across two official StreamVLN checkpoints and 32- and 64-step resets, both match the actions and generated tokens of full recomputation on common inputs. On a Jetson AGX Orin, the benchmark checkpoint's 32-step reset round trip falls from 2.1\,s to 0.51\,s. The eight-decision cycle shortens by 21.1\% at the deployment ROS boundary and 28.7\% at the benchmark request boundary. At an 800\,ms decision period, the primary 88-episode closed-loop study records a rise in design-weighted success from 11.31\% to 17.46\%, with late responses falling from 55.4\% to 4.1\%. Within each of the three controller settings, Early records the highest or tied-highest success count and the lowest late-response rate. ResetGuard recovers decision time by coordinating predictable reconstruction with live service.
\end{abstract}


\section{Introduction}

A navigation policy must deliver its next action while that action is still useful. Vision--language navigation (VLN) has progressed from graph-based instruction following to continuous embodied interaction~\cite{anderson2018r2r,krantz2020vlnce,savva2019habitat}, with streaming policies carrying visual and linguistic state across decisions~\cite{hong2021recurrent,chen2021hamt,wei2025streamvln}. Classical navigation stacks represent scene structure in maps and fields~\cite{nguyen2025semanticpf}. A streaming policy carries history in a bounded token context and periodically rebuilds its language-model state. That reconstruction concentrates work at a single decision, precisely where average throughput ceases to describe what the controller receives.

StreamVLN~\cite{wei2025streamvln} exposes this problem. Its slow--fast context model reconstructs language-model state every eighth decision. The reset re-encodes eight selected observations and prefills about 1,890 tokens before decoding can begin. We call this event a \emph{context reset}, distinct from an environment reset. StreamVLN's authors identify window-start prefill latency and demonstrate remote inference on an RTX~4090, whereas an onboard system must absorb the same reset without that link. We therefore study the public 7B policy on a Jetson AGX Orin, using its benchmark and deployment checkpoints.

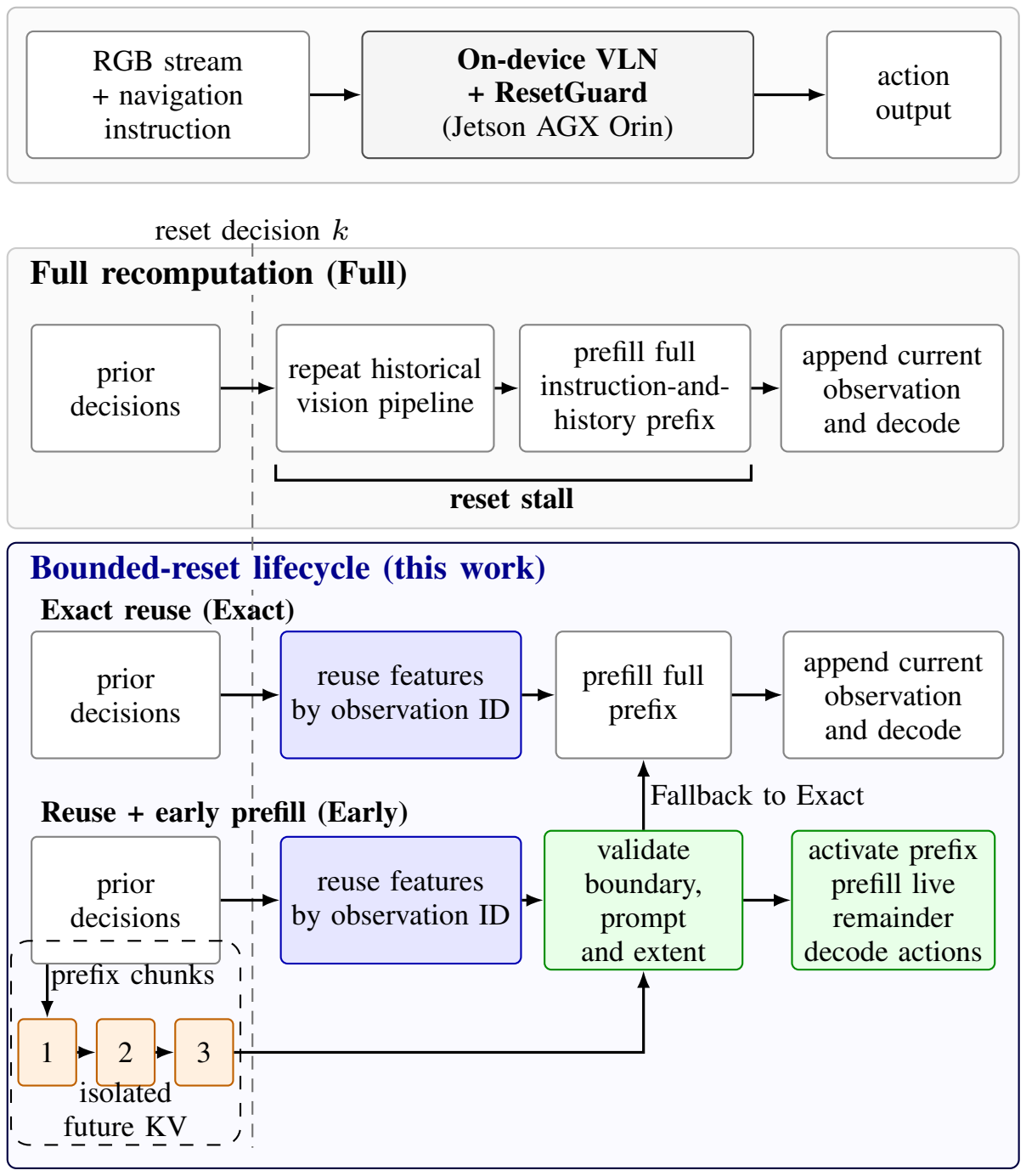
\begin{figure}[t]
\centering
\begin{tikzpicture}[
  x=1cm,y=1cm,scale=0.94,transform shape,
  font=\scriptsize,
  history/.style={draw=black!48,rounded corners=1.2pt,text width=15.0mm,
    minimum height=10.5mm,inner sep=0.3mm,align=center,fill=white},
  base/.style={draw=black!48,rounded corners=1.5pt,minimum height=10.5mm,
    inner xsep=0.7mm,inner ysep=0.6mm,align=center,fill=white},
  reuse/.style={draw=blue!70!black,rounded corners=1.5pt,minimum height=10.5mm,
    inner xsep=0.7mm,inner ysep=0.6mm,align=center,fill=blue!10},
  state/.style={draw=green!55!black,rounded corners=1.5pt,minimum height=11.5mm,
    inner xsep=0.6mm,inner ysep=0.5mm,align=center,fill=green!9},
  chunk/.style={draw=orange!75!black,rounded corners=1.2pt,minimum width=4.8mm,
    minimum height=5.5mm,inner sep=0.25mm,align=center,fill=orange!12},
  arrow/.style={-{Latex[length=1.35mm]},semithick},
  lane/.style={font=\scriptsize\bfseries,anchor=west}
]
\path[use as bounding box] (0,1.993) rectangle (8.42,-7.66);
\filldraw[fill=gray!3,draw=black!25,rounded corners=2pt]
  (0.02,0.52) rectangle (8.40,1.973);
\node[base,font=\scriptsize,text width=22mm] (inputs)
  at (1.35,1.25) {RGB stream\\+ navigation instruction};
\node[base,draw=black!70,fill=gray!8,minimum height=10.5mm,text width=31mm,font=\scriptsize]
  (onboard) at (4.58,1.25)
  {\textbf{On-device VLN}\\\textbf{+ ResetGuard}\\(Jetson AGX Orin)};
\node[base,font=\scriptsize,text width=13mm] (commands)
  at (7.53,1.25) {action\\output};
\draw[arrow] (inputs.east) -- (onboard.west);
\draw[arrow] (onboard.east) -- (commands.west);

\filldraw[fill=gray!4,draw=black!20,rounded corners=2pt]
  (0.02,-0.02) rectangle (8.40,-2.34);
\filldraw[fill=blue!2,draw=blue!25!black,rounded corners=2pt]
  (0.02,-2.46) rectangle (8.40,-7.64);

\draw[black!55,densely dashed] (2.05,0.02) -- (2.05,-7.47);
\node[font=\footnotesize\bfseries,anchor=west,fill=gray!4,inner sep=0.3mm]
  at (0.17,-0.25) {Full recomputation (Full)};
\node[font=\footnotesize\bfseries,anchor=west,text=blue!55!black,
  fill=blue!2,inner sep=0.3mm]
  at (0.17,-2.69) {Bounded-reset lifecycle (this work)};
\node[anchor=south,fill=white,inner xsep=0.7mm,inner ysep=0.2mm]
  at (2.05,0.02) {reset decision $k$};

\node[history] (b3) at (1.00,-1.18)
  {prior\\decisions};
\node[base,text width=16.6mm] (bv) at (3.15,-1.18)
  {repeat historical\\vision pipeline};
\node[base,text width=17.7mm] (bp) at (5.22,-1.18)
  {prefill full\\instruction-and-\\history prefix};
\node[base,text width=17.0mm] (br) at (7.35,-1.18)
  {append current\\observation\\and decode};
\draw[arrow] (b3)--(bv); \draw[arrow] (bv)--(bp); \draw[arrow] (bp)--(br);
\draw[semithick] (bv.south west) ++(0,-0.10) -- ++(0,-0.13)
  -- ([yshift=-0.23cm]bp.south east) -- ++(0,0.13);
\node[font=\scriptsize\bfseries,fill=gray!4,inner xsep=0.7mm,inner ysep=0pt]
  at (4.20,-2.09) {reset stall};

\node[lane] at (0.17,-3.03) {Exact reuse (Exact)};
\node[history] (e3) at (1.00,-3.72)
  {prior\\decisions};
\node[reuse,text width=18.5mm] (ec) at (3.28,-3.72)
  {reuse features\\by observation ID};
\node[base,text width=13.1mm] (ep) at (5.29,-3.72)
  {prefill full\\prefix};
\node[base,text width=16.8mm] (er) at (7.36,-3.72)
  {append current\\observation\\and decode};
\draw[arrow] (e3)--(ec); \draw[arrow] (ec)--(ep); \draw[arrow] (ep)--(er);

\node[lane] at (0.17,-4.71) {Reuse + early prefill (Early)};
\node[history] (a3) at (1.00,-5.42)
  {prior\\decisions};
\node[reuse,text width=18.5mm] (ac) at (3.28,-5.42)
  {reuse features\\by observation ID};
\node[state,text width=15.2mm] (validate) at (5.29,-5.42)
  {validate boundary,\\prompt and extent};
\node[state,text width=15.6mm] (activate) at (7.36,-5.42)
  {activate prefix\\prefill live remainder\\decode actions};
\draw[arrow] (a3)--(ac); \draw[arrow] (ac)--(validate);
\draw[arrow] (validate)--(activate);
\draw[arrow] (validate.north) -- node[right,font=\scriptsize,inner xsep=0.5mm]
  {Fallback to Exact} (ep.south);

\node[font=\scriptsize,anchor=south] (prefixlabel) at (1.06,-6.29) {prefix chunks};
\node[chunk] (c1) at (0.35,-6.68) {1};
\node[chunk] (c2) at (1.00,-6.68) {2};
\node[chunk] (c3) at (1.65,-6.68) {3};
\draw[arrow] ([xshift=-6.5mm]a3.south) -- (c1.north);
  \draw[arrow] (c1)--(c2); \draw[arrow] (c2)--(c3);
\node[font=\scriptsize,align=center,inner sep=0pt] (futurelabel)
  at (1.00,-7.15) {isolated\\future KV};
\node[draw,dashed,rounded corners,fit=(prefixlabel)(c1)(c2)(c3)(futurelabel),
  inner xsep=0.5mm,inner ysep=0.6mm] (futurebox) {};
\draw[arrow] (c3.east) -- (5.29,-6.68) -- (validate.south);

\end{tikzpicture}
\caption{On-device action delivery and the bounded context-reset lifecycle. Orange boxes are 512-token chunks that can pause between transformer blocks. Validated activation joins the prepared prefix with the live remainder, including the current observation. Blue boxes reuse features, green boxes validate and activate, and white boxes compute live.}
\label{fig:lifecycle}
\end{figure}

On the benchmark checkpoint with a 32-step reset, one full reset and seven steady decisions average 0.612\,s per decision at the request-round-trip boundary. Yet the reset itself takes 2.103\,s, against 0.399\,s for a steady decision. For evaluation, we adopt the 5\,Hz control rate in Habitat-Sim's official continuous-navigation example~\cite{habitatsim2026navigation}. StreamVLN returns four actions per decision, consumed one per 200\,ms tick, so the replenishment period is $4\times200=800$\,ms. A response arriving after this period misses the window in which its actions were due. The average fits the period while the reset consumes more than two periods. Reducing that concentrated stall is therefore a different objective from raising average inference throughput.

The reset is expensive, but it is also predictable. Every selected history observation has already passed through the vision encoder, and the instruction, history rule, and prompt template determine most of the next reset prefix before its current observation arrives. The opportunity is to exploit this repetition and future structure without changing the history, the reset period, or token positions. Preparation must also leave time for the intervening decisions. Uninterrupted preparation can stall live requests on the shared worker.

ResetGuard joins these opportunities through a contract between prepared and active state. \emph{Full} recomputes the reset. \emph{Exact} reuses projected visual features under observation identity. \emph{Early} also prepares the deterministic prefix in isolated future key--value state, abbreviated KV. Preparation advances as its history becomes available. Only a complete plan matching the live boundary and prompt can activate, and an incomplete or mismatched plan falls back to Exact. Fig.~\ref{fig:lifecycle} shows how this moves reset work before demand while keeping the current observation live.

ResetGuard runs both official checkpoints on RGB observations and a navigation instruction, with Habitat as the evaluation environment. It changes state reuse and scheduling without retraining, while decoder weights, history selection, prompts, and action conversion retain their deployed definitions. Common-input replays verify command preservation, while time-coupled simulation measures navigation as response timing changes observations.

Our contributions are:
\begin{itemize}
  \item \textbf{A lifecycle for advance reset preparation.} Observation identity and complete-plan validation connect reused features and prepared KV to the live reset. Block resumption lets preparation and live requests use one worker while retaining the prefill partition (Section~\ref{sec:lifecycle}).
  \item \textbf{Preserved outputs.} Exact and Early match Full on common inputs in all 1,839 deployment episodes (36,857 decisions) and both checkpoints' 32- and 64-step reset replays. Prefill controls change commands despite similar aggregate navigation quality (Section~\ref{sec:preservation}).
  \item \textbf{Recovered decision time.} Client-visible reset latency falls to 0.24--0.36 of Full. The gain survives the full decision cycle, including preparation that delays live requests (Section~\ref{sec:latency}).
  \item \textbf{Timely navigation across request policies.} Early couples timely action delivery with higher observed navigation success than Full under FIFO request issue. In the primary study, when newer observations replace pending requests, Early records lower rates of late responses, motion hold, and request replacement than Exact. Request-policy and preparation controls distinguish reset service gains, observation selection, and interference with live requests (Section~\ref{sec:closedloop}).
\end{itemize}

\section{Related Work}

Table~\ref{tab:positioning} compares five reset-specific properties. Identity scopes reuse by observation. Prepared denotes a designated prefix computed before its reset request. Position preserves reused KV positions and computes future KV at its target positions. Activation validates complete prepared state against the live request. Trace reports per-decision token and action comparisons.

\textbf{Streaming embodied policies.} StreamVLN's bounded context exposes the reset studied here~\cite{wei2025streamvln}. EfficientNav caches navigation maps on an AGX Orin~\cite{yang2025efficientnav}, OnFly keeps its KV prefix stable for onboard aerial navigation~\cite{zheng2026onfly}, and Reflex streams manipulation inference~\cite{guo2026reflex}. CSR extends a policy cache incrementally and offloads eviction to a parallel resource to remove latency spikes~\cite{karlsson2026csr}. ResetGuard prepares predictable reconstruction on the policy's compute queue and validates that state against the live request. LiveVLN overlaps sensing, remote inference, and motion at the controller~\cite{wang2026livevln}, motivating our latest-only control. That control changes the request stream, while ResetGuard reduces reset service time.

\textbf{Serving reuse and prefill scheduling.} Exact-prefix serving caches reuse KV at matching token positions~\cite{zheng2024sglang}. Prompt Cache supports modular reuse through a prompt schema~\cite{gim2024promptcache}. Sarathi-Serve partitions prefill and co-schedules chunks with decodes to limit interference in a batched server~\cite{agrawal2024sarathi}. A streaming reset presents a different source of work. Its future prefix can become known before any request for it exists, yet reconstruction leaves only about 300 leading tokens eligible for ordinary exact-prefix reuse. ResetGuard prepares the designated future prefix at its target positions and validates its completed extent at the reset.

\textbf{Visual and multimodal reuse.} VLN-Cache and FreqCache cache cross-frame visual tokens for navigation~\cite{zheng2026vlncache,zheng2026freqcache}, as does VLA-Cache for manipulation~\cite{xu2025vlacache}. VLCache reuses encoder and KV state for identical visual content across requests, selectively recomputing KV to account for changed context~\cite{qin2025vlcache}. Position-independent reuse methods correct or re-rotate cached state and evaluate task-level quality~\cite{yao2025cacheblend,liu2026cacheslide,ma2026kamera}. ResetGuard reuses position-independent projected features under observation identity. Prepared KV is position-dependent and activates only for its planned reset.

\begin{table}[t]
\caption{Properties under the reconstructed-reset contract. Checks, triangles, and dashes mark full, partial, and no support.}
\label{tab:positioning}
\centering
\scriptsize
\setlength{\tabcolsep}{2.6pt}
\begin{tabular}{L{3.45cm}ccccc}
\toprule
Design family & Identity & Prepared & Position & Activation & Trace \\
\midrule
Exact-prefix KV reuse~\cite{zheng2024sglang} & $\triangle$ & -- & \checkmark & -- & $\triangle$ \\
Chunked prefill scheduling~\cite{agrawal2024sarathi} & -- & -- & \checkmark & -- & -- \\
Schema-based modular KV reuse~\cite{gim2024promptcache} & $\triangle$ & $\triangle$ & \checkmark & -- & -- \\
Position-independent KV reuse~\cite{yao2025cacheblend,liu2026cacheslide,ma2026kamera,qin2025vlcache} & $\triangle$ & $\triangle$ & -- & -- & -- \\
Cross-frame visual token caches~\cite{zheng2026vlncache,zheng2026freqcache,xu2025vlacache} & $\triangle$ & -- & $\triangle$ & -- & -- \\
OnFly embodied memory~\cite{zheng2026onfly} & $\triangle$ & -- & \checkmark & -- & -- \\
CSR asynchronous reconciliation~\cite{karlsson2026csr} & -- & $\triangle$ & \checkmark & $\triangle$ & -- \\
Reflex streaming VLA cache~\cite{guo2026reflex} & -- & $\triangle$ & $\triangle$ & -- & $\triangle$ \\
This work & \checkmark & \checkmark & \checkmark & \checkmark & \checkmark \\
\bottomrule
\end{tabular}
\end{table}

\section{The Bounded Context Reset}
\label{sec:reset}

At each decision, a SigLIP-family tower~\cite{zhai2023siglip} projects 196 visual tokens from the current RGB frame, and a Qwen2-family decoder~\cite{yang2024qwen2} emits up to four future actions. Let $G=(R,H,A,s)$ denote environment steps per reset, history frames, actions per decision, and inference stride. StreamVLN's default $G=(32,8,4,4)$ gives a decision every four steps and a reset every eight decisions. We also evaluate $G=(64,8,4,4)$, with the context capacity its longer window requires, to test whether preservation and the latency gain extend to a longer reset period.

For a reset at environment step $t$, the eight history observations come from steps $i\,t/8$ for $i=0,\ldots,7$. The history therefore samples the elapsed interval $[0,t)$ uniformly. The reset prompt combines the instruction, template, $8\times196$ history tokens, and current observation. It contains about 1,890 tokens and restarts at position zero. We call the service of one decision a \emph{turn}. A steady turn appends one observation and decodes. A full reset turn also re-encodes history and prefills the reconstructed prefix.

Three properties of this geometry motivate ResetGuard, while the current observation remains a live input. With the complete request stream, every history observation was previously encoded as current input. Only the first history frame retains its token position across resets, which limits reuse of an old KV prefix. The instruction and template determine the future token layout, so each leading prefix segment becomes computable as soon as its required history features arrive.

\section{ResetGuard}
\label{sec:lifecycle}

Full recomputes the complete reset and serves as the baseline. Exact reuses historical features, and Early also prepares reset prefill before demand. Both retain the same history, prompts, and action conversion.

\subsection{Exact identity-scoped feature reuse}

Exact captures each projected feature tensor $P(x_i)$ before any position-dependent language operation and keys it by episode $e$ and environment step $i$. The same observation can then occupy a different history position without changing the reused tensor. At a reset, Exact assembles history features from this store and encodes any missing observation normally. Identity is immutable within an episode. The store uses a fixed-capacity arena sized for peak feature demand within the episode horizon. It prunes features ineligible for later resets and clears at episode transitions.

For the first 32-step reset, the eight history frames come from steps $0,4,\ldots,28$, all captured by preceding decisions. The frame at step 32 is new. Exact supplies stored history to the prompt that Full reconstructs, and Early can already have prepared its deterministic prefix. The live remainder incorporates step 32 and decodes the next four actions.

Visual similarity does not authorize reuse, and a position-dependent KV entry cannot replace a projected feature. Exact removes historical re-encoding while retaining live prefill of the reconstructed prefix in 512-token chunks. Thus a cache hit changes the work needed to supply an input, while preserving the input supplied to the decoder.

\begin{algorithm}[t]
\caption{ResetGuard: live service and future preparation}
\label{alg:resetguard}
\small
\begin{algorithmic}[1]
\Require Geometry $G$, chunk size $s_c=512$, one worker
\Statex $F$: features; $K_a,K_f$: active/future KV; $\rho=(b,p,n,c,r)$: plan; $\pi$: prepared KV extent
\Statex Clear $F,K_a,K_f,\rho$ and residuals at episode boundaries.
\Statex \textbf{On a live decision} $(e,t,x_t)$:
\State $F[e,t]\gets P(x_t)$ \quad (capture projected features)
\If{$t$ is a context reset}
  \State Rebuild live boundary $\hat b$ and token template $\hat p$
  \If{$\rho$ exists and Eq.~\eqref{eq:activate} holds}
    \State $K_a\gets K_f[0:\pi]$; prefill the live remainder
  \Else
    \State Discard future state and residuals
    \State Prefill via Exact: use $F$; encode missing history
  \EndIf
\Else
  \State Prefill the initial or steady prompt into $K_a$
\EndIf
\State Emit actions decoded from $K_a$
\Statex \textbf{After the response, if another reset is due:}
\State Retain $\rho$ if its target is the next valid reset; otherwise
\Statex \hspace{\algorithmicindent}create $\rho$ with $c,\pi\gets0$, $r\gets\mathrm{false}$; clear $K_f$ and residuals
\State $q\gets\sum_{j\ \mathrm{eligible}}\lceil B_j/O_j\rceil$
\Statex \hspace{\algorithmicindent}$B_j$: blocks left; $O_j$: opportunities through due decision
\While{the next unfinished chunk is eligible}
  \If{$q=0$ and live work is queued}
    \State \textbf{break}
  \EndIf
  \State Run/resume one block using $K_f$ at planned positions
  \State $q\gets\max(0,q-1)$
  \If{the chunk completes}
    \State $c\gets c+1$; $\pi\gets s_c c$; $r\gets(c=n)$
  \EndIf
\EndWhile
\State Save unfinished residuals; keep $K_f$ isolated
\State If yielded, resume the loop with $q=0$ after queued work,
\Statex \hspace{\algorithmicindent}unless a newer response replaces this opportunity
\end{algorithmic}
\end{algorithm}

\subsection{Early isolated future-KV preparation}

Early introduces \emph{future KV}, isolated from generation's active state. It prepares the next reset's first 1,536 tokens as three 512-token chunks at Full's absolute positions and numerical partition. Preparation ends at a chunk boundary before the current-observation tokens. The reset request supplies the remaining prefix and current observation.

Causal attention makes a leading chunk independent of later prompt tokens. The worker can therefore begin with the earliest available history and extend the prefix as further observations arrive. Future KV is computed for the next boundary's layout from the outset, so activation needs no position correction.

\textbf{Eligibility and progress.} A chunk becomes eligible when its required history features have been captured. Each response opens a preparation opportunity. The serialized worker first runs the required share, possibly spanning several blocks, then yields to queued live work at block boundaries (Algorithm~\ref{alg:resetguard}). For each eligible chunk, the share is the ceiling of its remaining blocks divided by the opportunities left through its due decision, including the current one. The final chunk is due one decision before the reset. Earlier chunks are due one decision before the final chunk becomes eligible, or at their own eligibility if later. These due decisions reserve the last opportunities for history that arrives latest.

For example, a chunk with eight blocks left and two opportunities remaining contributes four blocks to the current required share. Once the combined share is met, a queued request can run. With an empty queue, preparation may continue through additional eligible blocks. Progress made during this slack reduces the required share recomputed after the next response.

In \emph{block-resumable} preparation, execution pauses between transformer blocks while preserving the chunk's 512-token shape. Live service can overwrite shared activations, so resumption restores the prepared chunk's residuals, inputs, and target positions before continuing. This changes scheduling granularity while retaining the prefill partition, a distinction tested by the prefill controls in Section~\ref{sec:preservation}. Preparation tracks both saved block progress for resumption and completed chunks for activation. A chunk extends the prepared KV prefix only after it has passed through every transformer block.

\textbf{Activation.} Let the plan be $\rho=(b,p,n,c,r)$. Here $b$ is the target boundary and $p$ the complete reset token-ID template, including image placeholders. The planned and completed chunk counts are $n$ and $c$, and $r$ becomes ready when $c=n$. The live request reconstructs boundary $\hat b$ and template $\hat p$. History follows deterministically from the boundary, while feature eligibility ensures that preparation reads the corresponding captured observations. For chunk size $s_c=512$ and prepared KV extent $\pi$, activation requires
\begin{equation}
r\;\wedge\;\pi=s_c\,n\;\wedge\;\hat b=b\;\wedge\;\hat p=p.
\label{eq:activate}
\end{equation}
The boundary selects history, the template fixes instruction and layout, and readiness plus extent establishes completeness. Algorithm~\ref{alg:resetguard} applies this predicate before any future-KV row enters active state. Rejection runs Exact with stored features.

Three invariants govern feature reuse, preparation, and activation. One writer serializes active and future writes. Only validated activation exposes future-KV rows to generation. Plan identity $(b,p,n)$ stays immutable as progress $c$ increases, so a changed target discards the plan. Episode termination clears both KV regions, residual state, and features. Execution can therefore move ahead while generation reads only state authorized by its current request.

\subsection{Removal, relocation, and decision time}

Let $C_t$ denote current-observation encoding, live suffix prefill, and decoding. Let $B_t$ be the reset-prefix work performed live by Exact, and $H_t$ the historical re-encoding that Exact removes. Early relocates $P_t$ of that live prefill. Waiting behind outstanding preparation costs $W_t$, while validation and transfer cost $V_t$. At a backlog-free fixed-input reset,
\begin{equation}
\begin{aligned}
L_t^{\mathrm{full}}&=C_t+B_t+H_t,\qquad
L_t^{\mathrm{exact}}=C_t+B_t,\\
L_t^{\mathrm{early}}&=C_t+B_t-P_t+W_t+V_t.
\end{aligned}
\label{eq:cost}
\end{equation}
The gain over Exact is $\Delta_t=P_t-W_t-V_t$. Early recovers decision time when prepared work exceeds the interference and transfer it introduces. Measured reset times include validation and transfer. In the 32-step deployment replay, denoted deployment/32, Exact removes 486.5\,ms of historical encoding. Early relocates 993.2\,ms of live prefill while exposing 70.6\,ms of preparation wait and about 12\,ms of validation, transfer, and other overhead.

History availability determines which prefix work can move before demand. \emph{Client slack} is the time between live requests available for preparation. State capacity must hold the prepared prefix alongside active state. We evaluate one reset with the intervening steady decisions to include preparation paid between resets.

\subsection{Alternative reuse and request policies}

Exact and Early are the proposed lifecycles. The following controls vary reuse, execution shape, preparation, or request handling within the same runtime. \emph{Whole} runs Exact's live reset prefill in one pass and is the single-pass baseline for \emph{Prefix}, which also reuses the longest byte-identical same-position KV prefix from the previous reset. \emph{Prefix+Chunk} combines that predicate with 512-token prefill.

Two preparation controls retain the 512-token partition and activation predicate. \emph{Early Burst} drains ready chunks at an opportunity using chunk-atomic execution, which runs each chunk without pausing. \emph{Whole-prefix Early} waits for all required history, then prepares all three 512-token chunks as one job using chunk-atomic execution. Relative to Early, both change preparation schedule and execution mode together. A separate fixed-input test compares both execution modes at the same chunked schedule.

The controller-level \emph{latest-only} policy replaces a pending, unissued request when a newer observation arrives. First-in first-out (FIFO) issue retains pending requests in order. Latest-only reduces backlog by selecting observations, whereas Exact and Early reduce the service cost of the retained stream. The comparison tests both approaches and their composition through Early-latest.

\section{Evaluation Design}
\label{sec:design}

Inference with 8-bit Q8\_0 decoder weights runs on a 64-GB Jetson AGX Orin with locked clocks in maximum-performance mode, with Habitat on a separate host. We evaluate Q8\_0 conversions of both official StreamVLN checkpoints: \texttt{scalevln\_v1\_3} for \emph{benchmark} reproduction and \texttt{real\_world}, recommended for \emph{deployment}. Our C++17 reproduction retains StreamVLN's released graph, prompt, generation, and action conversion. The released code does not implement the voxel pruning in StreamVLN's paper, so our reproduction has none. Within each checkpoint, all Q8\_0 conditions share decoder weights, vision precision, sampler, and speculative decoding. Navigation quality metrics are SR (success rate) and SPL (success weighted by path length).

\begin{table}[t]
\caption{Evaluation inputs and reset settings.}
\label{tab:setup}
\centering
\scriptsize
\setlength{\tabcolsep}{3pt}
\begin{tabular}{L{2.1cm}L{1.35cm}L{3.95cm}}
\toprule
\multicolumn{3}{l}{\textbf{Shared configuration}} \\
\midrule
Reset / stride & \multicolumn{2}{l}{32 or 64 / 4 environment steps} \\
History / actions & \multicolumn{2}{l}{8 frames / 4 actions per decision} \\
Prepared / prompt & \multicolumn{2}{l}{1,536 / approximately 1,890 tokens} \\
Prefill partition & \multicolumn{2}{l}{512 tokens (alternatives below)} \\
\midrule
\textbf{Experiment} & \textbf{Checkpoint} & \textbf{Inputs and conditions} \\
\midrule
Full-split quality and preservation & Deployment & All 1,839 val-unseen episodes with 32-step resets and a 500-step limit. Simulation pauses during inference. \\
Replay, 32-step & Benchmark & 6 recorded video sequences \\
Replay, 32-step & Deployment & 1 recorded ROS sequence with 6 runs per condition, including prefill controls, energy, and memory \\
Replay, 64-step & Both & 3 recorded sequences per checkpoint with back-to-back and 800\,ms-paced requests \\
Prefill controls, 32-step & Deployment & Whole, Prefix, and Prefix+Chunk on the full-split corpus. 256- and 512-token Early on 380 common decisions. \\
Slack and execution mode, 32-step & Deployment & HTTP replay with 0--500\,ms added post-action gap. A local fixed-input replay compares execution modes at 0--200\,ms idle budget. \\
Primary navigation & Benchmark & 88 val-unseen episodes with 32-step resets at 5\,Hz control, an 800\,ms decision period, and up to 512 ticks \\
Supporting navigation & Deployment & 53 val-seen episodes with the same reset and control settings \\
\bottomrule
\end{tabular}
\end{table}

\textbf{Full-split policy quality.} PyTorch BF16 and Q8\_0 use the same deployment checkpoint and the full R2R-CE val-unseen split~\cite{krantz2020vlnce} under the protocol in Table~\ref{tab:setup}.

\textbf{Common inputs and timing.} Policy inference measures the policy call, excluding transport and any wait before it begins. Client-visible latency ends at action receipt and begins at request issue, ROS~2 publication, or capture, as labeled. The 32-step cycle estimate sums unrounded means for one reset and seven steady turns, excluding initial turns. The upload-inclusive estimate adds eight four-frame upload groups.

\textbf{Time-coupled navigation.} Our evaluation controller advances Habitat at the 5\,Hz rate introduced in Section~I. The controller requests four actions every four ticks, appends each response's actions to an action buffer, and applies one per 200\,ms tick in arrival order, giving the 800\,ms decision period. Responses enter the buffer even when late, and STOP takes effect when it is consumed. On underrun, \emph{zero-order hold}, abbreviated ZOH, repeats the last motion until new actions arrive. The \emph{frozen-state} controller applies no motion while ticks continue, testing whether the navigation gains persist without repeated motion during stalls. Episodes end at policy STOP or 512 ticks, canceling pending work. Success requires STOP within 3\,m of the goal.

The primary study uses a probability sample of 88 of the 1,839 R2R-CE val-unseen episodes, selected without outcome information. Sampling splits each of 11 scenes into short and long geodesic-path strata at the scene's median rank. Design-weighted SR and SPL use weights $N_h/n_h$, the population-to-sample count ratio in stratum $h$, to estimate performance across the full val-unseen split. The declared primary contrast is Early-FIFO-ZOH minus Full-FIFO-ZOH, tested on unweighted paired episode successes with an exact McNemar test. The supporting deployment study uses one fixed val-seen episode per scene, 53 in total, and reports plain proportions. Separate Holm adjustments cover the primary study's eight and supporting study's five secondary tests. All-response navigation timing includes initial turns, with counts specific to each condition.

\section{Results I: Preservation and Decision Time}
\label{sec:results}

\subsection{Output preservation across checkpoints and reset periods}
\label{sec:preservation}

Across the full val-unseen split, Q8\_0 SR and SPL are within one percentage point of PyTorch BF16, with slightly higher observed values (Table~\ref{tab:quality}). Within Q8\_0, Exact and Early match Full on all 36,857 compared decisions, preserving text, actions, KV positions, and outcomes.

\begin{table}[t]
\caption{Full-split navigation quality on all 1,839 R2R-CE val-unseen episodes with the deployment checkpoint.}
\label{tab:quality}
\centering
\scriptsize
\setlength{\tabcolsep}{5pt}
\begin{tabular}{lrrr}
\toprule
Policy & Successes / episodes & SR (\%) & SPL (\%) \\
\midrule
PyTorch BF16 & 985 / 1,839 & 53.56 & 46.83 \\
Q8\_0 Full / Exact / Early & 1,002 / 1,839 & 54.49 & 47.82 \\
\bottomrule
\end{tabular}
\end{table}

At the benchmark checkpoint with 32-step resets, all 555 compared decisions match in prompt tokens, projected-feature hash, generated tokens, actions, and KV position. At all 67 resets, Exact and Early hit the feature store, and Early activates complete prepared state. At 64 steps, all 275 compared decisions match for each checkpoint under each request schedule, with Early activating complete state at every reset. Control comparisons include only decisions with outputs from both members.

Whole, Prefix, and Prefix+Chunk reach SR of 54.21, 54.05, and 54.54, within 0.5 points of Full. Yet actions differ in 278 episodes for Whole vs.\ Exact, 108 for Prefix vs.\ Whole, and 113 for Prefix+Chunk vs.\ Exact. Whole flips 35 outcomes, with 20 successes unique to Full and 15 to Whole. Divergence begins at the changed live-prefill partition, consistent with shape-dependent floating-point execution. Even 256-token Early changes 35 of 380 decisions relative to 512-token Early. ResetGuard relocates work while retaining the 512-token partition.

\subsection{Reset stall, relocated cost, and the decision cycle}
\label{sec:latency}

\textbf{Removing and preparing reset work.} Table~\ref{tab:latency} shows Early taking 0.24--0.36 of Full's client-visible reset time across checkpoints, periods, and schedules. At the deployment/32 ROS boundary, Exact reduces Full's reset by 25.2\% and Early reduces Exact's by 62.9\%. The 800\,ms-paced schedule shifts each 64-step mean by less than 12\,ms.

\begin{table}[t]
\caption{Pooled mean reset latency (ms), excluding initial turns. The 64-step rows use back-to-back requests.}
\label{tab:latency}
\centering
\scriptsize
\setlength{\tabcolsep}{1.8pt}
\begin{tabular}{L{1.85cm}L{1.95cm}rrrc}
\toprule
Checkpoint / R & Timing interval & Full & Exact & Early & Early/Full \\
\midrule
deploy., 32 & ROS pub.$\to$receipt & 1933.8 & 1447.4 & 536.6 & 0.28 \\
bench., 32 & request round trip & 2103.0 & 1483.8 & 507.4 & 0.24 \\
deploy., 64 & capture$\to$receipt & 2282.3 & 1798.9 & 824.6 & 0.36 \\
bench., 64 & capture$\to$receipt & 2285.0 & 1797.9 & 824.1 & 0.36 \\
\bottomrule
\end{tabular}
\end{table}

\begin{figure}[t]
\centering
\begin{tikzpicture}[x=0.95mm,y=1cm,font=\scriptsize]
\def\rowa{0}\def\rowb{-0.38}\def\rowc{-0.76}
\def\rowd{-1.85}\def\rowe{-2.23}\def\rowf{-2.61}
\node[anchor=east] at (-1,\rowa) {Full};
\node[anchor=east] at (-1,\rowb) {Exact};
\node[anchor=east] at (-1,\rowc) {Early};
\fill[black!70] (0,\rowa-0.13) rectangle (21.030,\rowa+0.13);
\fill[blue!65!black] (0,\rowb-0.13) rectangle (14.838,\rowb+0.13);
\fill[orange!85!black] (0,\rowc-0.13) rectangle (5.074,\rowc+0.13);
\node[anchor=west] at (21.3,\rowa) {2,103\,ms};
\node[anchor=west] at (15.1,\rowb) {1,484\,ms};
\node[anchor=west] at (8.6,\rowc) {507\,ms};
\draw[red!70!black,densely dashed] (8,\rowa+0.22) -- (8,\rowc-0.22) node[below,inner sep=1pt,text=red!70!black] {800\,ms period};
\node[anchor=west,font=\scriptsize\bfseries] at (-9,\rowa+0.45) {Reset turn (round trip)};
\node[anchor=east] at (-1,\rowd) {Full};
\node[anchor=east] at (-1,\rowe) {Exact};
\node[anchor=east] at (-1,\rowf) {Early};
\fill[black!70] (0,\rowd-0.13) rectangle (21.030,\rowd+0.13);
\fill[black!25] (21.030,\rowd-0.13) rectangle (48.975,\rowd+0.13);
\fill[blue!65!black] (0,\rowe-0.13) rectangle (14.838,\rowe+0.13);
\fill[blue!20] (14.838,\rowe-0.13) rectangle (42.764,\rowe+0.13);
\fill[orange!85!black] (0,\rowf-0.13) rectangle (5.074,\rowf+0.13);
\fill[orange!25] (5.074,\rowf-0.13) rectangle (34.921,\rowf+0.13);
\node[anchor=west] at (49.2,\rowd) {4,898\,ms};
\node[anchor=west] at (43.0,\rowe) {4,276\,ms ($-12.7\%$)};
\node[anchor=west] at (35.2,\rowf) {3,492\,ms ($-28.7\%$)};
\node[anchor=west,font=\scriptsize\bfseries] at (-9,\rowd+0.45) {Mean-based eight-decision cycle};
\end{tikzpicture}
\caption{Reset latency and a mean-based eight-decision cycle at the benchmark checkpoint with 32-step resets, measured at the request-round-trip boundary. Dark segments are the reset turn and light segments the seven steady turns.}
\label{fig:cycle}
\end{figure}
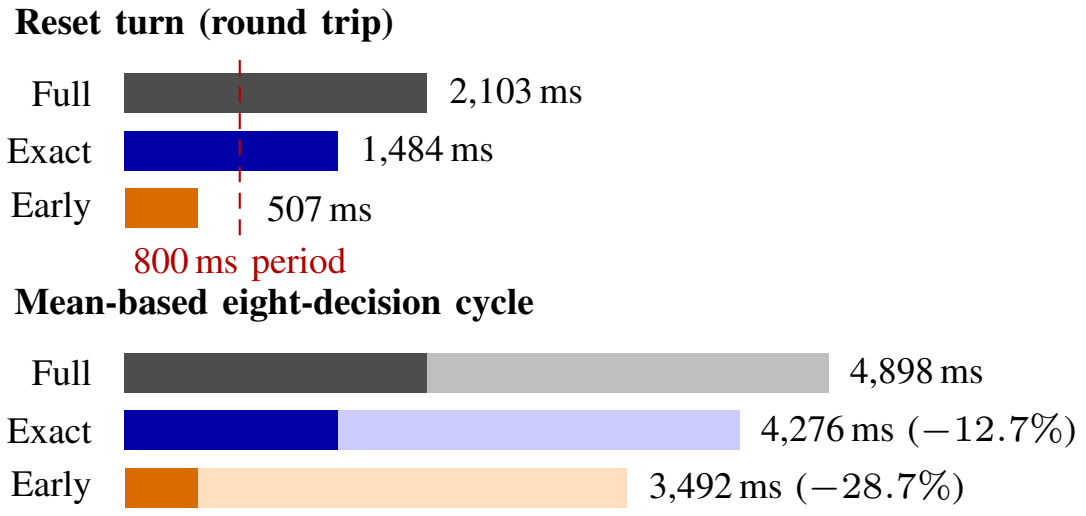

\textbf{The gain survives the decision cycle.} Table~\ref{tab:e2e} summarizes latency pooled over six benchmark sequences, with 67 reset and 482 steady turns per lifecycle. Steady policy inference remains nearly unchanged, while Early's request round trip includes waiting for preparation on the shared worker. Early saves 1,595.6\,ms per reset while adding 27.2\,ms per steady round trip, shortening the cycle by 28.7\%, or 22.8\% with four-frame uploads per decision. Fig.~\ref{fig:cycle} shows the reset share falling from 43\% to 15\%. The deployment ROS cycle likewise shortens by 21.1\%, from 4,760.8 to 3,754.6\,ms, including 55.9\,ms of added delay per steady turn.

\begin{table*}[t]
\caption{Latency at the benchmark checkpoint, 32-step reset (ms). Parentheses give changes from Full.}
\label{tab:e2e}
\centering
\scriptsize
\setlength{\tabcolsep}{5.5pt}
\begin{tabular}{L{5.6cm}rrr}
\toprule
Timing measure & Full & Exact & Early \\
\midrule
Reset turn, policy inference & 2101.7 & 1482.6 ($-29.5\%$) & 499.5 ($-76.2\%$) \\
Reset turn, request round trip & 2103.0 & 1483.8 ($-29.4\%$) & 507.4 ($-75.9\%$) \\
Steady turn, policy inference & 397.94 & 397.73 ($-0.05\%$) & 397.96 ($<0.01\%$) \\
Steady turn, request round trip & 399.2 & 398.9 ($-0.07\%$) & 426.4 ($+6.8\%$) \\
Eight-decision cycle, policy inference & 4887.3 & 4266.7 ($-12.7\%$) & 3285.2 ($-32.8\%$) \\
Eight-decision cycle, request round trip & 4897.5 & 4276.4 ($-12.7\%$) & 3492.1 ($-28.7\%$) \\
Eight-decision cycle, round trip + frame upload & 6225.9 & 5617.7 ($-9.8\%$) & 4804.3 ($-22.8\%$) \\
\bottomrule
\end{tabular}
\end{table*}

\textbf{Fitting the 800\,ms period.} Early returns all 288 non-initial deployment/32 ROS turns within the period, with a maximum of 731.5\,ms. Full, Exact, and the three prefill controls each exceed it on 36 turns. At 64 steps, Early's reset takes 692.7--704.0\,ms from publication, but 813--825\,ms from capture across both checkpoints. The roughly 120\,ms capture-to-publication interval determines whether the response fits.

\begin{figure*}[t]
\centering
\includegraphics[width=\textwidth]{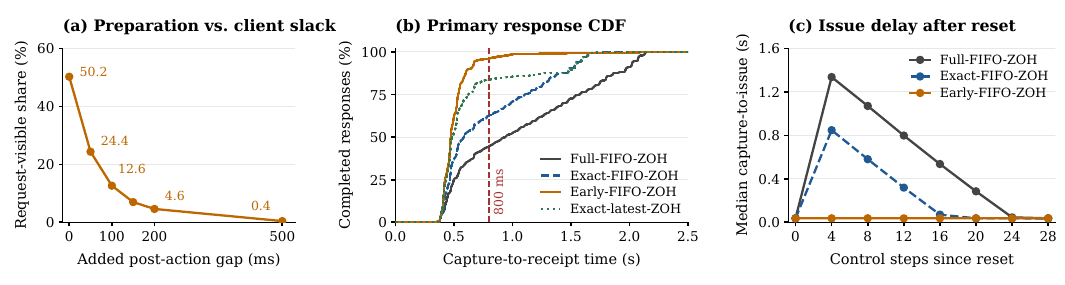}
\caption{(a) Request-visible preparation share against added post-action gap in a fixed-input HTTP replay on the deployment checkpoint at 32 steps. (b) Empirical cumulative distribution functions (CDFs) of capture-to-receipt times over all completed responses for four conditions of the primary 88-episode ZOH study. (c) Median delay from observation capture to request issue for the three FIFO-ZOH lifecycles, aligned at each context-reset request (step 0). Control steps are 200\,ms apart, with requests every four steps. Completed requests are pooled by step, excluding the initial window.}
\label{fig:results}
\end{figure*}

\textbf{Slack hides preparation.} Request-visible share divides the preparation wait exposed to requests by total preparation time. The share is 18.8\% in the benchmark and 47.2\% in the deployment 32-step replay, whose client gaps and endpoints differ. A controlled HTTP replay therefore varies only added post-action gap. The share falls from 50.2\% at zero gap to 4.6\% at 200\,ms and 0.4\% at 500\,ms (Fig.~\ref{fig:results}a), while median policy inference stays at 400.9--401.3\,ms.

\textbf{Block resumption reduces exposed steady-turn tail latency.} On a deployment/32 sequence, we compare block-resumable and chunk-atomic execution at the same 512-token schedule. The \emph{idle budget} is the time each turn allows preparation before inference. Effective turn time is inference time plus preparation beyond that budget. Across steady turns at 0, 100, and 200\,ms idle budget, the two-replay median of the 95th-percentile (p95) effective turn time falls from 763 to 632, 664 to 529, and 564 to 474\,ms. Token sequences match between modes. With zero idle budget, resuming eliminates two turns over 800\,ms per replay but raises reset-exposed preparation from 56.7 to 136.3\,ms, leaving total effective time nearly unchanged. At 100/200\,ms idle budget, totals fall by 9.4\%/8.0\%.

\textbf{Ordinary prefix reuse leaves most of the stall.} In the full-split corpus it applies at 1,838 of 3,631 resets, covering 8.23\% of prefix tokens overall and about 300 of 1,890 when applicable. The deployment/32 ROS reset takes 1,649.5, 1,467.9, and 1,298.0\,ms under Whole, Prefix, and Prefix+Chunk. Early reaches 536.6\,ms, 58.7\% below Prefix+Chunk, the fastest of these prefill controls. All three controls exceed one decision period and change corpus actions.

\subsection{Activation and resource cost}
\label{sec:cost}

Complete state activates at all 662 primary Early-FIFO resets under ZOH and frozen-state control and all 226 supporting Early-FIFO resets. Early-latest activates 306 of 330 primary and 201 of 219 supporting resets, and each incomplete plan falls back to Exact. Five injected protocol faults and five plan-field mutations likewise fall back or reject activation without exposing prepared state.

At deployment/32, startup resident memory increases by 96.5\,MiB for the feature store and 122.0\,MiB for future state, totaling about 2.3\% over Full. The combined 64-step startup increment is 0.212--0.218\,GiB. Energy per decision, integrated from three power rails over each replay, is 31.3, 28.3, and 27.4\,J for Full, Exact, and Early, against 27.2--30.1\,J for the prefill controls. Fixed-capacity additional state thus recovers decision time with lower replay energy than Full.

\section{Results II: Navigation and Action Delivery}

\subsection{Closed-loop navigation at the decision period}
\label{sec:closedloop}

Primary Early-FIFO-ZOH records a 6.15-point increase in design-weighted SR, with 16 successes against Full's 10 (Table~\ref{tab:closedloop}). The unweighted discordant pairs are 10 Early-only and four Full-only, giving exact McNemar $p=0.1796$. For completed capture-to-receipt responses, p50 is median latency and Late is the percentage exceeding 800\,ms. Under FIFO-ZOH, Full's median exceeds the period, whereas Exact's and Early's fit within it. Hold is the percentage of control ticks that repeat motion on underrun, which queued actions can postpone even when responses are late. Superseded is the percentage of scheduled requests replaced before issue and is zero under FIFO.

Fig.~\ref{fig:results}b compares all-response distributions for the three FIFO-ZOH conditions and Exact-latest-ZOH. FIFO-ZOH reset responses average 2,043.7, 1,559.1, and 565.1\,ms for Full, Exact, and Early, and Early's reset-only p95 of 661.8\,ms also fits the period.

Reset stalls also delay subsequent FIFO requests, although the reset request itself is issued promptly in all three lifecycles. At the first request after reset, median capture-to-issue delay is 1,337\,ms for Full, 848\,ms for Exact, and 36\,ms for Early (Fig.~\ref{fig:results}c). Early stays near the reset request's own issue delay throughout the window.

\begin{table}[t]
\caption{Navigation at 800\,ms. Primary SR/SPL are design-weighted and supporting values unweighted. Parentheses show success counts. Bold marks each study's largest count. Early Burst and Whole-prefix Early use FIFO-ZOH.}
\label{tab:closedloop}
\centering
\footnotesize
\setlength{\tabcolsep}{2.0pt}
\begin{tabular}{L{2.2cm}rrrrrr}
\toprule
Condition & SR (\%) & SPL (\%) & p50 & Late & Hold & Superseded \\
 & & & (ms) & (\%) & (\%) & (\%) \\
\midrule
\multicolumn{7}{l}{Primary, 88 val-unseen episodes, benchmark checkpoint} \\
Full-FIFO-ZOH & 11.31 (10) & 8.44 & 938 & 55.4 & 3.8 & 0 \\
Exact-FIFO-ZOH & 17.23 (16) & 11.48 & 584 & 37.4 & 2.2 & 0 \\
Early-FIFO-ZOH & 17.46 (16) & 12.98 & 473 & 4.1 & 0.1 & 0 \\
Full-FIFO-frozen & 8.21 (7) & 5.77 & 938 & 55.7 & 0 & 0 \\
Exact-FIFO-frozen & 12.19 (11) & 8.47 & 578 & 36.9 & 0 & 0 \\
Early-FIFO-frozen & 17.46 (16) & 12.98 & 472 & 3.9 & 0 & 0 \\
Full-latest-ZOH & 18.91 (17) & 12.33 & 530 & 30.4 & 12.3 & 11.0 \\
Exact-latest-ZOH & 20.13 \textbf{(18)} & 14.40 & 484 & 16.3 & 9.7 & 9.3 \\
Early-latest-ZOH & 19.74 \textbf{(18)} & 14.05 & 472 & 3.7 & 1.0 & 1.3 \\
Early Burst & 17.68 (16) & 13.42 & 494 & 11.3 & 0.7 & 0 \\
\midrule
\multicolumn{7}{l}{Supporting, 53 val-seen episodes, deployment checkpoint, ZOH} \\
Full-FIFO & 5.66 (3) & 2.94 & 924 & 53.9 & 3.2 & 0 \\
Exact-FIFO & 5.66 (3) & 3.50 & 566 & 36.6 & 2.1 & 0 \\
Early-FIFO & 28.30 (15) & 18.60 & 468 & 2.9 & 0.1 & 0 \\
Full-latest & 18.87 (10) & 10.91 & 527 & 30.8 & 12.2 & 11.1 \\
Early-latest & 30.19 \textbf{(16)} & 19.56 & 469 & 2.8 & 1.1 & 1.5 \\
Whole-prefix Early & 15.09 (8) & 9.43 & 508 & 22.5 & 1.3 & 0 \\
\bottomrule
\end{tabular}
\end{table}

In the supporting study, Early-FIFO succeeds on 15 episodes against Exact-FIFO's three, with 13 Early-only and one Exact-only success, exact $p=0.0018$, and Holm-adjusted $p=0.0092$. All 226 Early-FIFO reset responses arrive within 800\,ms, while all 288 Full-FIFO reset responses arrive after 1,600\,ms.

\textbf{Timeliness and navigation.} Primary Exact and Early each succeed on 16 episodes, with eight successes unique to each. Early reduces late responses from 37.4\% to 4.1\% and raises SPL from 11.48\% to 12.98\%, serving the retained request stream more promptly at the same success count.

Frozen-state control removes repeated motion during underrun. Early succeeds on 16 episodes against Full's seven (Table~\ref{tab:closedloop}), with eight-test Holm $p=0.180$. When Habitat pauses during inference in a common-input control, all three lifecycles succeed on the same 32 of 53 supporting episodes.

\textbf{Observation selection and reset service time.} Primary Full-latest and Exact-latest reach 17 and 18 successes, above Early-FIFO's 16, while superseding 11.0\%/9.3\% of requests and holding motion on 12.3\%/9.7\% of ticks (Table~\ref{tab:closedloop}). Early-FIFO supersedes no observations and holds on 0.1\%. Dropping observations also changes reuse. Exact-FIFO-ZOH hits all 456 resets, while Exact-latest-ZOH re-encodes history at 105 of 342.

Early-latest combines the two approaches. In the primary study, it matches Exact-latest's 18 successes, with 10 successes unique to each. It records a 472\,ms p50 and 3.7\% late responses, while superseding 1.3\% of requests and holding on 1.0\% of ticks. In the supporting study it succeeds on 16 episodes against Early-FIFO's 15. Request selection and reset acceleration compose at separate stages, letting the application choose its observation policy while retaining validated preparation.

\subsection{Preparing early while serving live requests}
\label{sec:source}

On the primary 88 episodes, Early Burst uses FIFO-ZOH and is compared with the primary Early-FIFO-ZOH results. Both succeed on 16 episodes, with two successes unique to each and exact $p=1$. Burst raises all-response capture-to-receipt p95 from 703.5 to 925.2\,ms and late responses to 11.3\%, despite activating all 328 resets (Table~\ref{tab:closedloop}).

Supporting Whole-prefix Early succeeds on eight episodes against Early's 15, with two successes unique to it and nine to Early, and five-test Holm $p=0.2617$. Its all-response p95 rises from 674 to 1,145\,ms, and late responses from 2.9\% to 22.5\%, despite activating all 240 resets. Early lowers the all-response p95 against both preparation controls while completing the prepared prefix.

\section{Discussion}
\label{sec:discussion}

\textbf{Preparation and live service.} Ordinary prefix reuse accelerates the small prefix that retains its old positions. ResetGuard prepares a larger deterministic prefix at its future positions. Early Burst and Whole-prefix Early complete that prefix but expose longer response tails. The reset and the intervening decisions therefore need to be scheduled together.

\textbf{Preservation and timely interaction.} The prefill controls show that similar aggregate quality can accompany changed commands. Retaining the prefill partition lets Early move execution in time while preserving Full's commands on common inputs. Earlier action delivery changes later observations in time-coupled navigation, allowing trajectories and outcomes to differ.

\textbf{Transfer follows the reset structure.} A candidate policy needs immutable observation identity, a deterministic future prefix at known positions, and enough eligible work and client slack before the reset boundary. Measuring preparation wait, transfer cost, and state demand at the intended client boundary shows whether the reset gain survives the full decision cycle. Our scope is on-device action delivery through the retained policy interface, evaluated with inference on Orin and time-coupled Habitat.

\textbf{Future work.} We will study periodic replanning, with plan-specific identities, completeness criteria, and activation boundaries. Measurements across policies and devices will test how changes in plan timing and available compute affect the decision time recovered by advance preparation.

\section{Conclusion}

ResetGuard turns predictable context reconstruction into identity-scoped feature reuse, isolated future-KV preparation, and validated activation. Block resumption coordinates preparation with live requests while preserving the prefill partition. Across both official StreamVLN checkpoints and both reset periods, Exact and Early match Full's actions and generated tokens on common inputs. On a Jetson AGX Orin, the benchmark 32-step reset round trip falls from 2.1\,s to 0.51\,s. The measured 32-step decision cycles shorten by 21.1\% at the deployment ROS boundary and 28.7\% at the benchmark request boundary, including request-visible preparation. In time-coupled navigation, Early couples timely action delivery with higher observed success than Full under FIFO issue and composes with latest-only request selection. ResetGuard thus recovers on-device decision time without retraining while retaining the policy's robot-command interface.

\section*{ACKNOWLEDGMENT}

The authors used ChatGPT and Claude for code development and to refine the algorithm, analyses, and results presentation. They reviewed and edited all AI output and take full responsibility for the article.

\begingroup
\sloppy
\footnotesize
\bibliographystyle{IEEEtran}
\bibliography{references}
\endgroup

\end{document}